\documentclass[letterpaper, 10 pt, conference]{ieeeconf}

\IEEEoverridecommandlockouts   
\usepackage{cite}
\usepackage{amsmath,amssymb,amsfonts}
\usepackage{graphicx}
\usepackage{algorithm}
\usepackage{algpseudocode}
\usepackage[caption=false,font=footnotesize]{subfig}
\usepackage{xcolor}
\usepackage{capt-of}
\usepackage{eso-pic}

\newtheorem{definition}{Definition}
\newtheorem{lemma}{Lemma}
\newtheorem{proposition}{Proposition}
\newtheorem{theorem}{Theorem}

\newtheorem{remark}{Remark}

\title{\LARGE \bf
Reachability-Based Approximation of Control Invariant Sets \\ with Migrating Samples for Control Barrier Function Synthesis}

\author{Yeongho Song$^{1\dagger}$, Hongro Jang$^{1\dagger}$, and Hyondong Oh$^{1*}$, \textit{Senior Member, IEEE}
\thanks{$^{1}$The authors are with the Department of Mechanical Engineering,
Korea Advanced Institute of Science and Technology, Daejeon 34141,
Republic of Korea
{\tt\small \{yh.song, hlomk35, h.oh\}@kaist.ac.kr}}
\thanks{$^{\dagger}$Equal contribution as co-first authors.}
\thanks{$^{*}$Corresponding author.}
\thanks{This work was supported by the InnoCORE program of the Ministry of Science and ICT (\#N10260008) and Korea Institute of Planning and Evaluation for Technology in Food, Agriculture, Forestry(IPET) through (Smart Farm Innovation Technology Development Program), funded by Ministry of Agriculture, Food and Rural Affairs(MAFRA) (RS-2025-02219411).}
}
\begin{document}
\AddToShipoutPictureFG*{\AtPageUpperLeft{\raisebox{-0.5in}{\makebox[\paperwidth][c]{\parbox{7in}{\centering\footnotesize This work has been submitted to the IEEE for possible publication. Copyright may be transferred without notice, after which this version may no longer be accessible.}}}}}

\maketitle
\thispagestyle{empty}
\pagestyle{empty}

\begin{abstract}
Control barrier functions (CBFs) enforce safety in real time through a quadratic-program safety filter.
Under input saturation, however, the safety filter remains feasible only if the safe region of the CBF is a control invariant set.
The largest such set, the maximal control invariant set (MCIS), is characterized by Hamilton--Jacobi (HJ) reachability through a value function, whose grid-based computation scales exponentially with the state dimension.
This letter approximates the MCIS by running the reachability recursion over a few samples whose positions are part of the iteration.
The samples migrate along the gradient of the value function estimate, obtained by Gaussian process regression, and come to rest where the HJ equation is satisfied.
A CBF is then synthesized by subtracting a constant margin from the value function estimate, to keep its safe region inside the MCIS despite the estimation error.
Because this safe region is not guaranteed to be control invariant, randomized verification bounds the fraction of its states that violate a finite-step return condition, with a number of test states independent of the dimension.
Simulations on a Dubins vehicle show a more accurate estimate than fixed placements yield, and safe navigation under input saturation.
\end{abstract}

\section{Introduction}
\label{sec:intro}

Safety is a critical concern in autonomous systems, and control barrier functions (CBFs)~\cite{ames2016control} are a widely adopted real-time safety mechanism.
A CBF designates a safe region within a specified safe set, and a quadratic program filter (CBF-QP) keeps the system inside the region by minimally modifying a nominal controller~\cite{wabersich2023data,song2025distributed}.
Under input saturation, however, the CBF-QP can become infeasible, because safe regions built from distance geometry can include states from which no admissible input can preserve safety.
Explicit feasibility constraints~\cite{xiao2022sufficient} reshape the safety filter rather than the safe region.
Persistent feasibility requires the safe region to be a control invariant set (CIS), a region the system can be kept within for all time using admissible inputs.
Several constructions provide a CBF whose safe region is a CIS.
Backup CBFs enlarge a known CIS by forward integration under a backup controller~\cite{chen2021backup}, and the value function of a fixed policy is itself such a CBF~\cite{so2024train}.
Both constructions, however, certify only the CIS induced by the chosen controller, in general a strict subset of the region where some admissible controller can preserve safety.

A CBF whose safe region is the maximal control invariant set (MCIS), the largest CIS, keeps the safety filter feasible wherever some admissible controller can preserve safety.
Hamilton--Jacobi (HJ) reachability~\cite{mitchell2005time} characterizes the MCIS as the zero-superlevel set of a value function derived from the safety function specifying the safe set.
This value function can in principle serve as the CBF~\cite{choi2021robust}, but computing it requires solving the HJ partial differential equation on a dense state-space grid, whose cost grows exponentially with the state dimension.
Decomposition into lower-dimensional subsystems~\cite{chen2018decomposition} reduces the cost but requires a decomposable structure and still grids each subsystem.

\begin{figure}[t]
  \centering
  \includegraphics[width=0.92\linewidth]{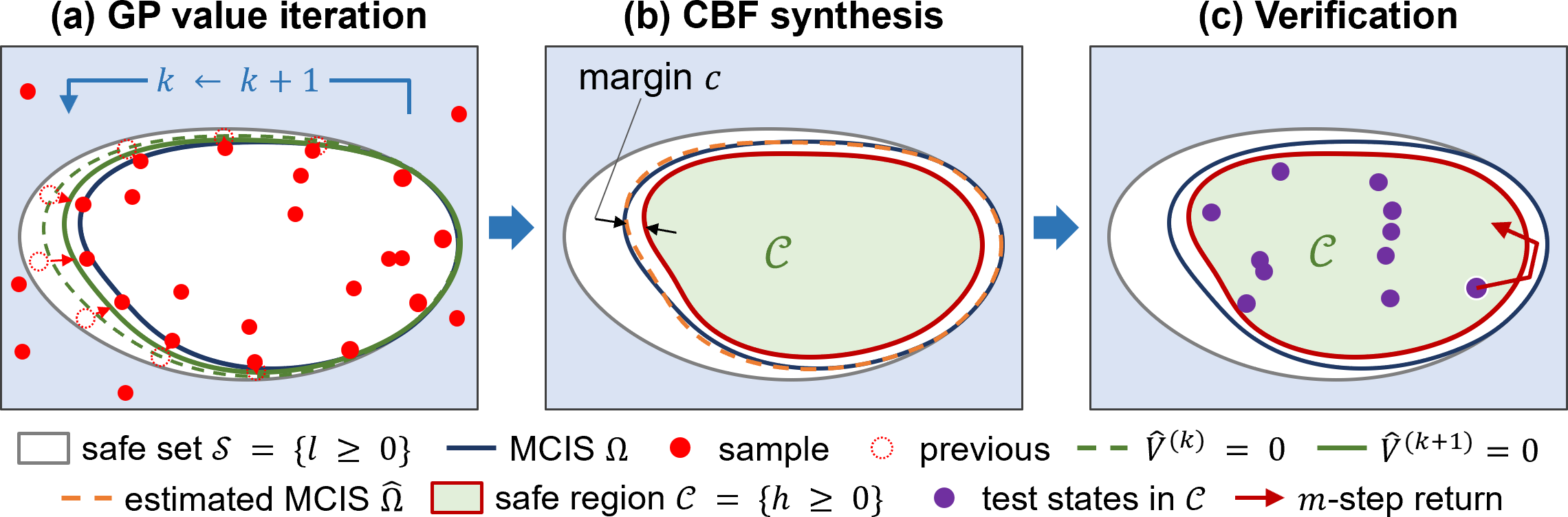}
  \vspace{-1.5ex}
  \caption{Overview of the proposed method.
  (a)~Samples near $\partial \mathcal{S}$ migrate inward as the value function estimate $\hat{V}^{(k)}$ is updated by GP regression.
  (b)~The CBF $h = \hat{V} - c$ keeps its safe region $\mathcal{C}$ inside $\hat{\Omega}$ by the margin $c$.
  (c)~Test states bound the fraction of $\mathcal{C}$ that fails the $m$-step return.}
  \label{fig:overview}
\end{figure}

Scattered samples offer an alternative to the dense grid in the reachability computation.
Neural networks approximate the value function from samples drawn uniformly~\cite{bansal2021deepreach} or concentrated near the safe set boundary~\cite{djeridane2006neural}.
In both cases the sample distribution is chosen before the computation, so the estimate is accurate only where the samples are dense.
The estimate must thus be accurate near the boundary of the MCIS, which is unknown in advance.
Moreover, the value function estimate is inexact, so a safe region built from it can fail to be invariant.
A trajectory that leaves the region, however, remains safe as long as it stays in the safe set and returns to the region within a finite time, a relaxed condition called recurrence~\cite{liu2025recurrent} that can be verified a posteriori.

This letter approximates the MCIS by the zero-superlevel set of a value function estimate, obtained by running the reachability recursion with Gaussian process (GP) regression over a few samples whose positions are part of the iteration.
Figure~\ref{fig:overview} summarizes the proposed method.
The contributions of this letter are threefold.
i)~In the proposed sample migration rule, the samples start near the specified safe set boundary and migrate along the gradient of the current value function estimate to track the estimated boundary, moving only while the value lies below the safety function and coming to rest only where the HJ equation is satisfied.
ii)~GP value iteration with the safety function as prior mean provides this estimate, which is smooth with closed-form gradients.
A CBF is then synthesized by subtracting from the estimate a constant margin that compensates for its estimation error.
iii)~Randomized a posteriori verification bounds the fraction of states in this safe region that violate the finite-step return condition of recurrence, which yields a CIS when every state returns, with a number of test states independent of the state dimension.
Simulations on a Dubins vehicle compare the migration with uniform-grid and fixed placements in MCIS approximation, and the synthesized CBF with a distance-based CBF under input saturation.

\section{Preliminaries}

\label{sec:prelim}

\subsection{System Model}
\label{sec:model}

We consider the continuous-time control-affine system
\begin{equation}
\dot{x} = f(x) + g(x)\, u, \quad x(0) = x_0,
\label{eq:system}
\end{equation}
where $x \in \mathcal{X} \subset \mathbb{R}^n$ is the state,
$u \in \mathcal{U} \subset \mathbb{R}^{n_u}$ is the control input, and
$f: \mathcal{X} \to \mathbb{R}^n$, $g: \mathcal{X} \to \mathbb{R}^{n \times n_u}$
are Lipschitz continuous.
The domain $\mathcal{X}$ and the control set $\mathcal{U}$ are compact, and $\mathbb{U}$ is the set of measurable control signals ${u: [0, \infty) \to \mathcal{U}}$.
Then, for any $x_0 \in \mathcal{X}$ and $u \in \mathbb{U}$, system~\eqref{eq:system} admits a unique solution $\xi(t; x_0, u)$, called the trajectory.

Safety is specified through a Lipschitz continuous function $l: \mathcal{X} \to \mathbb{R}$, referred to as the safety function.
Its zero-superlevel set defines the safe set $\mathcal{S} = \{x \in \mathcal{X} \mid l(x) \geq 0\}$, whose boundary $\partial \mathcal{S}$ is the zero-level set of $l$.
A natural choice for $l$ is the signed distance to the unsafe region.
For a region with $J$ obstacles, $l = \min_j d_j$, where $d_j$ is the signed distance to obstacle $j$ and is continuously differentiable on an open set $\mathcal{D} \supseteq \mathcal{S}$.
Since this minimum is not differentiable where two of the $d_j$ attain it, we adopt the soft minimum
\begin{equation}
l(x) = -\frac{1}{\lambda}\log\sum_{j=1}^{J} e^{-\lambda\, d_j(x)},
\label{eq:softmin}
\end{equation}
which is continuously differentiable on $\mathcal{D}$ for any sharpness $\lambda > 0$.
Because $l \le \min_j d_j$, the safe set $\mathcal{S}$ contains no state inside an obstacle.
The safety specification requires the trajectory to remain in $\mathcal{S}$, that is, $\xi(t; x_0, u) \in \mathcal{S}$ for all $t \geq 0$.

\subsection{Control Barrier Functions and Reachability}
\label{sec:cbf}

A CBF~\cite{ames2016control} enforces the safety specification by designating a safe region $\mathcal{C} \subseteq \mathcal{S}$ through a smooth function whose zero-superlevel set is $\mathcal{C}$.

\begin{definition}
\label{def:cbf}
A function $h: \mathcal{X} \to \mathbb{R}$ is a
control barrier function for system~\eqref{eq:system} on
$\mathcal{C} = \{x \in \mathcal{X} \mid h(x) \geq 0\}$ if $h$ is continuously differentiable on an open set containing $\mathcal{C}$ and there exists a
class-$\mathcal{K}$ function $\alpha$ such that
\begin{equation}
\sup_{u \in \mathcal{U}}\,
\bigl[\, L_f h(x) + L_g h(x)\, u + \alpha(h(x))\,\bigr]
\geq 0, \quad \forall x \in \mathcal{C},
\label{eq:cbf_cond}
\end{equation}
where $L_f h = \nabla h^\top f$ and $L_g h = \nabla h^\top g$ are the Lie
derivatives of $h$ along $f$ and $g$.
\end{definition}

Any locally Lipschitz feedback $u(x) \in \mathcal{U}$ that satisfies the
inequality in~\eqref{eq:cbf_cond} renders $\mathcal{C}$ forward
invariant~\cite{ames2016control}.
A safe controller is obtained by minimally modifying the input of a nominal controller $u_{\mathrm{nom}}(x)$,
\begin{equation}
\begin{aligned}
\pi(x) = \operatorname*{arg\,min}_{u \in \mathcal{U}}\;
  & \|u - u_{\mathrm{nom}}(x)\|^2 \\
\text{s.t.}\;
  & L_f h(x) + L_g h(x)\, u + \alpha(h(x)) \geq 0,
\end{aligned}
\label{eq:cbf_qp}
\end{equation}
whose constraint is affine in $u$, so that~\eqref{eq:cbf_qp} is a quadratic
program when $\mathcal{U}$ is a polytope. This
CBF-QP is referred to as the safety filter.

Because the inputs are bounded, the safety filter~\eqref{eq:cbf_qp} can be infeasible where no $u \in \mathcal{U}$ satisfies its constraint.
Persistent feasibility therefore requires $\mathcal{C}$ to be a CIS, where every $x_0 \in \mathcal{C}$ admits $u \in \mathbb{U}$ with $\xi(t; x_0, u) \in \mathcal{C}$ for all $t \geq 0$.
The largest CIS in $\mathcal{S}$, the least conservative safe region, is the MCIS $\Omega = \{x_0 \in \mathcal{X} \mid \exists\, u \in \mathbb{U},\; \xi(t; x_0, u) \in \mathcal{S}\ \ \forall t \geq 0\}$.
Since it contains every CIS in $\mathcal{S}$, every trajectory from outside it leaves $\mathcal{S}$ in finite time.

HJ reachability~\cite{mitchell2005time} characterizes $\Omega$ as the
zero-superlevel set of the infinite-horizon value function
\[
V(x) := \sup_{u \in \mathbb{U}} \;\inf_{t \geq 0}\;
         l\bigl(\xi(t; x, u)\bigr),
\]
so that $\Omega = \{x \in \mathcal{X} \mid V(x) \geq 0\}$. This value function is a viscosity solution of the stationary HJ equation
\begin{equation}
\min\Bigl\{ \max_{u \in \mathcal{U}} \nabla V(x)^\top \bigl(f(x) + g(x)\,u\bigr),\; l(x) - V(x) \Bigr\} = 0.
\label{eq:hjvi_inf}
\end{equation}
In discrete time, $V$ is obtained by the dynamic programming recursion of HJ reachability, called the reachability recursion,
\begin{equation}
V^{(k+1)}(x) = \min\Bigl\{ l(x),\; \max_{u \in \mathcal{U}} V^{(k)}\!\bigl(x^{+}(x,u)\bigr) \Bigr\},
\label{eq:vi}
\end{equation}
where $x^{+}(x,u) = x + \Delta t\,(f(x)+g(x)u)$ is the one-step propagated state with time step $\Delta t > 0$, initialized at \mbox{$V^{(0)} = l$}, with $V^{(k)} \to V$ as $k \to \infty$ and ${\Delta t \to 0}$~\cite{akametalu2023minimum}.
 
Taking $V$ itself as the CBF would be ideal, but as a viscosity solution it may not be differentiable at some states, where its gradient and the safety filter~\eqref{eq:cbf_qp} are undefined.
A continuously differentiable approximation of $V$ is therefore needed, which motivates the GP regression below.
 
\subsection{Gaussian Process Regression}
\label{sec:gp}
The value function $V$ is approximated by GP regression on scattered samples, modeling $V \sim \mathcal{GP}(\mu_0(x), \kappa(x,x'))$ with prior mean $\mu_0(x)$ and positive definite kernel $\kappa(x,x')$.
Let $X = \{x_i\}_{i=1}^{N}$ be the samples and $y = (y_1, \dots, y_N)^\top$ their labels, where $y_i = V(x_i) + \epsilon_i$ and $\epsilon_i \sim \mathcal{N}(0, \sigma_n^2)$ is noise.
The posterior mean at $x_* \in \mathcal{X}$ is then
\begin{equation}
\label{eq:gp}
\mu(x_*) = \mu_0(x_*) + \kappa_{*X}^\top
           \bigl(K + \sigma_n^2 I\bigr)^{-1}
           \bigl(y - \mu_0(X)\bigr),
\end{equation}
where $K$ and $\kappa_{*X}$ are the Gram matrix and the cross-covariance vector with entries $\kappa(x_i, x_j)$ and $\kappa(x_*, x_i)$, respectively.
Here the labels are computed by value iteration, so $\sigma_n^2$ acts as a regularization parameter rather than a measurement noise variance.
We take the posterior mean as the value function estimate $\hat{V} = \mu$.

The choice of the prior mean matters where the samples are sparse, because $\kappa_{*X}$ vanishes far from them and $\mu(x_*)$ reverts to $\mu_0(x_*)$.
Since $V(x) \leq l(x)$ for all $x \in \mathcal{X}$, we adopt the safety function as the prior mean,
\begin{equation}
\mu_0(x) = l(x),
\label{eq:prior}
\end{equation}
which lets the GP learn the difference $V - l$ and anchors the posterior to
a known upper bound on $V$ where the samples are too sparse to be informative.
If $\kappa$ is smooth, $\hat{V}$ inherits the continuous differentiability of $l$ in~\eqref{eq:softmin} on $\mathcal{D}$.
Its gradient follows in closed form by differentiating~\eqref{eq:gp}.

\section{GP Value Iteration with Migrating Samples}
\label{sec:method}

This section approximates $\Omega$ by the estimated MCIS $\hat{\Omega} = \{x \in \mathcal{X} \mid \hat{V}(x) \ge 0\}$, running the recursion~\eqref{eq:vi} with GP regression over a finite sample set rather than a dense grid.
The accuracy of $\hat{\Omega}$ is decided near the boundary $\{V = 0\}$ of $\Omega$. Since this boundary is not known in advance, a placement fixed beforehand cannot concentrate a small budget there.
The proposed method therefore treats the sample positions as part of the iteration and moves the samples inward as the estimate evolves, so that they keep representing the boundary.

\subsection{GP Value Iteration}
\label{sec:method_vi}

For the samples $\{x_i\}_{i=1}^{N}$, let $y_i^{(k)}$ denote the label carried by $x_i$ at iteration $k$, which takes the place of $y_i$ in~\eqref{eq:gp}.
At each iteration, the GP with the safety function prior
mean~\eqref{eq:prior} is fit to $\{(x_i, y_i^{(k)})\}_{i=1}^{N}$. Let $\hat{V}^{(k)}$ denote the resulting posterior mean.
The recursion~\eqref{eq:vi} evaluates $V^{(k)}$ at the propagated state $x^{+}(x_i, u)$, which in general is not a sample and thus carries no label.
Following GP value iteration~\cite{deisenroth2009gaussian}, $V^{(k)}$ in~\eqref{eq:vi} is replaced by $\hat{V}^{(k)}$, which is defined in closed form on $\mathcal{X}$, and the labels are updated by
\begin{equation}
y_i^{(k+1)} = \min\Bigl\{\, l(x_i),\;
   \max_{u \in \mathcal{U}} \hat{V}^{(k)}\bigl(x^{+}(x_i, u)\bigr) \,\Bigr\},
\label{eq:vi_sample}
\end{equation}
with the labels initialized at $y_i^{(0)} = l(x_i)$.
To first order in $\Delta t$, the maximum over $u$ in~\eqref{eq:vi_sample} is attained at an extreme point of $\mathcal{U}$, because $\hat{V}^{(k)}(x^{+}(x_i,u)) \approx \hat{V}^{(k)}(x_i) + \Delta t\, \nabla \hat{V}^{(k)}(x_i)^\top (f(x_i)+g(x_i)u)$ is affine in $u$.
The GP is then refit to the updated labels for the next iteration.
This refit requires computing $(K + \sigma_n^2 I)^{-1}$ in~\eqref{eq:gp}, which takes $\mathcal{O}(N^3)$ operations.
The state dimension $n$ enters the refit and the label update~\eqref{eq:vi_sample} only through evaluations of $\kappa$, $f$, $g$, and $l$, so at a fixed sample budget $N$, the cost per iteration does not grow exponentially with $n$.

\subsection{Sample Migration}
\label{sec:method_migration}

To concentrate the sample budget near the boundary, a fraction of the samples is initialized near $\partial \mathcal{S}$, the boundary of the initial iterate $V^{(0)} = l$, as in~\cite{djeridane2006neural}, and the rest uniformly over $\mathcal{X}$.
Since $V(x) \le l(x)$ for all $x \in \mathcal{X}$, the true boundary $\{V = 0\}$ generally lies inside $\mathcal{S}$ rather than on $\partial \mathcal{S}$.
The samples must therefore move inward, along the gradient of the current estimate $\hat{V}^{(k)}$, to keep representing the boundary.
Hereafter, $x_i^{(k)}$ denotes the position of the $i$th sample at iteration $k$.
Each sample moves only where $\hat{V}^{(k)}$ violates the HJ equation~\eqref{eq:hjvi_inf} at its position, by the migration rule
\begin{equation}
x_i^{(k+1)} = x_i^{(k)} - \nu \, \gamma_i^{(k)} \, w_i^{(k)},
\label{eq:migration}
\end{equation}
where $\nu > 0$ is the step size.
The gap $\gamma_i^{(k)} = \min\{1,\, [\,l(x_i^{(k)}) - \hat{V}^{(k)}(x_i^{(k)})\,]_+\}$, with $[a]_+ = \max\{a, 0\}$, measures how far the estimate at the sample lies below the safety function.
This gap is zero where $\hat{V}^{(k)}(x_i^{(k)}) \ge l(x_i^{(k)})$ and is capped at one.
The normal velocity
\[
w_i^{(k)} = \frac{\bigl\langle \nabla \hat{V}^{(k)}(x_i^{(k)}),\,
                  \dot{x}^{*}(x_i^{(k)})\bigr\rangle}
                 {\|\nabla \hat{V}^{(k)}(x_i^{(k)})\|^{2}}\,
            \nabla \hat{V}^{(k)}(x_i^{(k)})
\]
is the component of $\dot{x}^{*}$ along the value gradient, with $w_i^{(k)} = 0$ where $\nabla \hat{V}^{(k)} = 0$.
Here $\dot{x}^{*}(x) = f(x) + g(x)\,u^*(x)$ is the closed-loop vector field under the value-maximizing input $u^*(x) = \operatorname*{arg\,max}_{u \in \mathcal{U}} \nabla \hat{V}^{(k)}(x)^\top \bigl(f(x) + g(x)\,u\bigr)$.
As for the maximum in~\eqref{eq:vi_sample}, $u^*(x)$ lies at an extreme point of $\mathcal{U}$ and is computed in closed form from the GP gradient.
The label update~\eqref{eq:vi_sample} is then applied at $x_i = x_i^{(k+1)}$.
The iteration stops when $\|\hat{V}^{(k)} - \hat{V}^{(k-1)}\|_\infty$ falls below a tolerance $\eta$ or $k$ reaches $k_{\max}$, and $\hat{V}^{(k)}$ becomes the final estimate $\hat{V}$.

\begin{remark}
\label{rem:projection}
The migration rule~\eqref{eq:migration} uses only the normal velocity $w_i^{(k)}$.
The tangential component $\dot{x}^{*} - w_i^{(k)}$ only moves a sample along a level set of $\hat{V}^{(k)}$, without changing the value it represents.
Discarding it also prevents the samples from collapsing along trajectories into near-duplicate points that make the Gram matrix $K$ ill-conditioned.
\end{remark}

\subsection{Characterization of Rest Positions}
\label{sec:method_rest}

The rest positions, where the iteration would ideally stop, show where the migration rule~\eqref{eq:migration} drives the samples.
To characterize these positions, the migration rule is expressed through the Hamiltonian of~\eqref{eq:hjvi_inf}.
For a continuously differentiable function $W$, the largest rate at which $W$ can change under admissible inputs is given by this Hamiltonian,
\[
H_W(x) := \max_{u \in \mathcal{U}} \nabla W(x)^\top \bigl(f(x) + g(x)\,u\bigr).
\]
As $\langle \nabla \hat{V}^{(k)}, \dot{x}^{*}\rangle = H_{\hat{V}^{(k)}}$ by definition of $u^*$, \eqref{eq:migration} becomes
\[
x_i^{(k+1)} = x_i^{(k)} - \nu\,\gamma_i^{(k)} H_{\hat{V}^{(k)}} \nabla \hat{V}^{(k)} / \|\nabla \hat{V}^{(k)}\|^2,
\]
so a sample moves toward larger $\hat{V}^{(k)}$ when $H_{\hat{V}^{(k)}} < 0$.
The following lemma states when this displacement vanishes.

\begin{lemma}
\label{lem:rule}
At any $x$, the displacement $-\nu\,\gamma\,w$
of~\eqref{eq:migration} vanishes if and only if
$\hat{V}^{(k)}(x) \ge l(x)$ or $H_{\hat{V}^{(k)}}(x) = 0$.
\end{lemma}

Lemma~\ref{lem:rule} holds because, for $\nu > 0$, the displacement vanishes exactly when $\gamma = 0$ or $w = 0$, that is, when $\hat{V}^{(k)}(x) \ge l(x)$ or $H_{\hat{V}^{(k)}}(x) = 0$, as $H_{\hat{V}^{(k)}}(x) = 0$ wherever $\nabla \hat{V}^{(k)}(x) = 0$.
Since the labels~\eqref{eq:vi_sample} never exceed $l$, $\hat{V}^{(k)}(x_i) \ge l(x_i)$ at a sample $x_i$ reduces to $\hat{V}^{(k)}(x_i) = l(x_i)$ up to the regression residual $e_i$, where $e_i = \hat{V}^{(k)}(x_i) - y_i^{(k)}$.
The HJ equation~\eqref{eq:hjvi_inf} requires $V(x) = l(x)$ or $H_V(x) = 0$ at every state, so a sample comes to rest only where $\hat{V}^{(k)}$ satisfies this necessary condition of the HJ equation.

To measure how far $\hat{V}^{(k)}$ is from satisfying the recursion~\eqref{eq:vi} at the rest positions, we use its one-step residual,
\begin{equation}
 \delta^{(k)}(x) := \min\Bigl\{\, l(x),\;
   \max_{u \in \mathcal{U}} \hat{V}^{(k)}\bigl(x^{+}(x,u)\bigr) \Bigr\} - \hat{V}^{(k)}(x),
\label{eq:residual}
\end{equation}
which vanishes exactly where $\hat{V}^{(k)}$ satisfies~\eqref{eq:vi}.

\begin{proposition}
\label{prop:rest}
Suppose that at iteration $k$ all samples are at rest, that is, $x_i^{(k+1)} = x_i^{(k)}$ and $y_i^{(k+1)} = y_i^{(k)}$ for all $i$.
Then every sample satisfies $|\delta^{(k)}(x_i)| = |e_i|$.
\end{proposition}

\begin{proof}
At rest, the label update~\eqref{eq:vi_sample} at $x_i$ returns the current label, so $y_i^{(k)} = \min\{l(x_i), \max_{u} \hat{V}^{(k)}(x^{+}(x_i,u))\}$.
Subtracting $\hat{V}^{(k)}(x_i)$ from both sides gives $-e_i = y_i^{(k)} - \hat{V}^{(k)}(x_i) = \delta^{(k)}(x_i)$.
\end{proof}

By Proposition~\ref{prop:rest}, $\hat{V}^{(k)}$ violates~\eqref{eq:vi} at the samples at rest only by $e_i$, which vanishes in the limit $\sigma_n^2 \to 0$.
In this sense, the samples at rest are collocation points of~\eqref{eq:vi}~\cite{giesl2007meshless}, while elsewhere~\eqref{eq:vi} is not enforced.

\section{CBF Synthesis and Verification}
\label{sec:synth}

\subsection{CBF Synthesis and One-Step Invariance}

After the GP value iteration terminates, the CBF is synthesized by subtracting a constant margin from the final estimate $\hat{V}$ of Section~\ref{sec:method_migration},
\begin{equation}
h(x) := \hat{V}(x) - c, \qquad c \geq 0 .
\label{eq:cbf_synth}
\end{equation}
The safe region $\mathcal{C} = \{x \in \mathcal{X} \mid h(x) \ge 0\}$ is thus the superlevel set of $\hat{V}$ at level $c$ and hence $\mathcal{C} \subseteq \hat{\Omega}$.
Since $\hat{V}$ is continuously differentiable on $\mathcal{D}$ with closed-form gradients, so is $h$, which satisfies the differentiability condition in Definition~\ref{def:cbf} provided that $\mathcal{C} \subseteq \mathcal{D}$.
Its Lie derivatives $L_f h$ and $L_g h$ are also available in closed form.
Near the boundary of $\hat{\Omega}$, states outside $\Omega$ with $\hat{V}(x) \ge 0 > V(x)$ can exist because of the estimation error $\hat{V} - V$.
The margin removes them wherever $\hat{V} - V < c$.
If the estimation error stays below $c$ on all of $\mathcal{C}$, then $\mathcal{C} \subseteq \Omega \subseteq \mathcal{S} \subseteq \mathcal{D}$.

Even if $\mathcal{C} \subseteq \Omega$, $\mathcal{C}$ is not necessarily a CIS.
In discrete time, $\mathcal{C}$ is a CIS in $\mathcal{S}$ if $\mathcal{C} \subseteq \mathcal{S}$ and every $x \in \mathcal{C}$ satisfies the one-step invariance condition
\begin{equation}
h\bigl(x^{+}(x,u)\bigr) \ge 0 \quad \text{for some } u \in \mathcal{U}.
\label{eq:onestep}
\end{equation}
Both conditions follow if the residual~\eqref{eq:residual} of $\hat{V}$ vanishes everywhere, since $l(x) \ge \hat{V}(x) \ge c \ge 0$ on $\mathcal{C}$ places $x$ in $\mathcal{S}$, and $\max_{u \in \mathcal{U}} \hat{V}(x^{+}(x,u)) \ge \hat{V}(x) \ge c$ gives~\eqref{eq:onestep}.
By Proposition~\ref{prop:rest}, however, the residual remains $|e_i|$ even at samples at rest, nothing constrains it elsewhere, and whether $\hat{V}$ overestimates $V$ by less than $c$ is unknown.
Therefore, both $\mathcal{C} \subseteq \mathcal{S}$ and~\eqref{eq:onestep} must be checked a posteriori, and a deterministic grid over $\mathcal{C}$ grows exponentially with the dimension.

\subsection{Randomized A Posteriori Verification}
\label{sec:verify}

Both $\mathcal{C} \subseteq \mathcal{S}$ and the one-step invariance condition~\eqref{eq:onestep} are therefore verified by a randomized test.
At any state where~\eqref{eq:onestep} fails, the system remains safe if it can return to $\mathcal{C}$ within a few steps without leaving $\mathcal{S}$.
For an integer $m \ge 1$, a state $x \in \mathcal{C}$ is called $m$-step returning if inputs $u_1, \dots, u_\tau \in \mathcal{U}$ with $1 \le \tau \le m$ produce a returning segment $s_0 = x$, $s_j = x^{+}(s_{j-1}, u_j)$ with $l(s_j) \ge 0$ for all $j = 0, \dots, \tau$ and $h(s_\tau) \ge 0$.
The one-step case $m = 1$ recovers~\eqref{eq:onestep}, and allowing $m$ steps relaxes the invariance of $\mathcal{C}$ to control recurrence~\cite{liu2025recurrent}.

\begin{proposition}
\label{prop:recur}
Suppose every $x \in \mathcal{C}$ is $m$-step returning, and let $\bar{\mathcal{C}}$ be the union of $\mathcal{C}$ with all states visited by returning segments from $\mathcal{C}$.
Then $\bar{\mathcal{C}}$ is a CIS of the discrete-time model in $\mathcal{S}$ that contains $\mathcal{C}$.
\end{proposition}

\begin{proof}
Every returning segment satisfies $l \ge 0$ at the states it visits, so $\bar{\mathcal{C}} \subseteq \mathcal{S}$.
From any state of $\bar{\mathcal{C}}$, a segment that visits it continues in $\bar{\mathcal{C}}$ and reaches a state of $\mathcal{C}$ within $m$ steps.
Concatenating returning segments from successively reached states yields an infinite sequence of states in $\bar{\mathcal{C}}$.
\end{proof}

Since $\mathcal{C}$ contains infinitely many states, the proposed verification bounds the measure of the failure set
\[
\mathcal{F} = \{x \in \mathcal{C} \mid x \text{ is not } m\text{-step returning}\}.
\]
Every state of $\mathcal{C}$ outside $\mathcal{S}$ belongs to $\mathcal{F}$, as a returning segment must start in $\mathcal{S}$, so this bound covers both $\mathcal{C} \subseteq \mathcal{S}$ and the return condition that relaxes~\eqref{eq:onestep}.
The bound is obtained by testing states $z$ drawn from $\mathcal{C}$, where $z$ passes if a returning segment is found, by trying finitely many inputs for a one-step segment and otherwise building a greedy segment of at most $m$ steps applying at each step the input that maximizes $h$ at the next state.
Furthermore, a drawn state may fail the test, in which case the region is rejected and another candidate region is tested, so the guarantee must account for the number of candidates.
The following theorem bounds the measure of $\mathcal{F}$ of the first passing candidate by a randomized verification argument~\cite{tempo2013randomized}.

\begin{theorem}
\label{thm:cert}
Let $K$ candidate regions $\mathcal{C}$, each with failure set $\mathcal{F}$ and uniform distribution $P$, be fixed in advance, and let $\varepsilon_{\mathrm{v}}, \rho \in (0,1)$.
If every tested candidate uses $N_{\mathrm{v}} \ge \ln(K/\rho)/\varepsilon_{\mathrm{v}}$ states drawn i.i.d.\ from its $P$, independently across candidates, then the first candidate whose states all pass satisfies $P(\mathcal{F}) \le \varepsilon_{\mathrm{v}}$ with confidence at least $1-\rho$.
\end{theorem}

\begin{proof}
Since $l$, $h$, and $x^{+}$ are continuous and $\mathcal{U}$ is compact, $\mathcal{C} \setminus \mathcal{F}$ is a finite union of superlevel sets of continuous functions of $x$, so $\mathcal{F}$ is a Borel set, fixed once $h$ is given.
Consider a candidate with $P(\mathcal{F}) > \varepsilon_{\mathrm{v}}$.
A state passes the test only if it lies in $\mathcal{C} \setminus \mathcal{F}$, which has probability $P(\mathcal{C} \setminus \mathcal{F}) < 1 - \varepsilon_{\mathrm{v}}$.
By independence, all $N_{\mathrm{v}}$ states of this candidate then pass with probability at most $(1-\varepsilon_{\mathrm{v}})^{N_{\mathrm{v}}} \le e^{-\varepsilon_{\mathrm{v}} N_{\mathrm{v}}} \le \rho/K$.
The returned candidate violates the claimed bound only if it is such a candidate, and at most $K$ candidates exist, so the union bound gives probability at most $\rho$.
\end{proof}

\begin{algorithm}[t]
\caption{Overall procedure}
\label{alg:main}
\begin{algorithmic}[1]
\Require $l$, $f$, $g$, $N$, $\Delta t$, $\nu$, $\eta$, $k_{\max}$, $c_0$, $\Delta c$, $c_{\max}$, $N_{\mathrm{s}}$, $N_{\mathrm{v}}$, $m$, $\varepsilon_{\mathrm{v}}$, $\rho$
\State Initialize $\{x_i^{(0)}\}_{i=1}^{N}$ near $\partial \mathcal{S}$ and set $y_i^{(0)} \gets l(x_i^{(0)})$
\For{$k = 0, 1, \dots, k_{\max}$ \textbf{until} $\|\hat{V}^{(k)} - \hat{V}^{(k-1)}\|_\infty < \eta$}
  \State Fit the GP to the samples to obtain $\hat{V}^{(k)}$
  \State Move the samples to $x_i^{(k+1)}$ by~\eqref{eq:migration}
  \State Update the labels at $x_i^{(k+1)}$ to $y_i^{(k+1)}$ by~\eqref{eq:vi_sample}
\EndFor
\State $\hat{V} \gets \hat{V}^{(k)}$
\For{$c = c_0, c_0 + \Delta c, \dots, c_{\max}$}
  \State Synthesize $h \gets \hat{V} - c$ by~\eqref{eq:cbf_synth}, $\mathcal{C} \gets \{x \mid h(x) \ge 0\}$
  \State Draw $N_{\mathrm{s}}$ selection states $\tilde{z}_j$ from $\mathcal{C}$
  \If{every $\tilde{z}_j$ is $m$-step returning}
    \State Draw $N_{\mathrm{v}} \ge \ln(K/\rho)/\varepsilon_{\mathrm{v}}$ test states $z_j$ from $\mathcal{C}$
    \If{every $z_j$ is $m$-step returning}
      \State \Return $h$ and $\mathcal{C}$
    \EndIf
  \EndIf
\EndFor
\State \Return no certificate
\end{algorithmic}
\end{algorithm}

The factor $K$ inside the logarithm is the cost of repeating the test.
In the overall procedure, the $K$ candidates are the safe regions of $h = \hat{V} - c$ for $c = c_0, c_0 + \Delta c, \dots, c_{\max}$, fixed before any test.
At each margin, $N_{\mathrm{s}}$ selection states $\tilde{z}_j$ are drawn from $\mathcal{C}$ as a pre-check, and the test runs on $N_{\mathrm{v}}$ separate test states only when every $\tilde{z}_j$ is $m$-step returning.
A failed test enlarges the margin, and the first margin whose test states all pass is returned with the guarantee of Theorem~\ref{thm:cert}.
Unlike the recurrence verification in~\cite{liu2025recurrent}, which certifies cells covering the state space through Lipschitz bounds, the test needs neither a cover nor a Lipschitz constant, and $N_{\mathrm{v}}$ does not depend on the dimension.

Algorithm~\ref{alg:main} summarizes the overall procedure, from sample-based value iteration to synthesis and verification.

\section{Simulation Results}
\label{sec:results}

\begin{figure}[t]
{\captionof{table}{Simulation parameters.}\label{tab:params}}
\centering
{\footnotesize
\begin{tabular}{ll}
\hline
$v$, $|u|_{\max}$, $\Delta t$ & $1$, $1$, $0.01$ \\
$r$, domain & $1$, $[-2.5,2.5]^2 \times [-\pi,\pi)$ \\
lengthscales, $\sigma_f^2$, $\sigma_n^2$ & $[1.5,\,1.5,\,0.9,\,0.9]$, $3$, $10^{-3}$ \\
initialization & fraction $0.4$ near $\partial\mathcal{S}$, remainder uniform \\
$\nu$, $k_{\max}$ & $0.005$, $1500$ \\
$c_0$, $\Delta c$, $c_{\max}$ & $0$, $0.01$, $0.5$ \\
$N_{\mathrm{s}}$, $m$ & $40\,000$, $150$ \\
$\varepsilon_{\mathrm{v}}$, $\rho$ & $2.8\times 10^{-4}$, $10^{-3}$ \\
\hline
\end{tabular}\par}
  \vspace{1.5ex}
  \centering
  \subfloat[]{\includegraphics[width=0.48\linewidth]{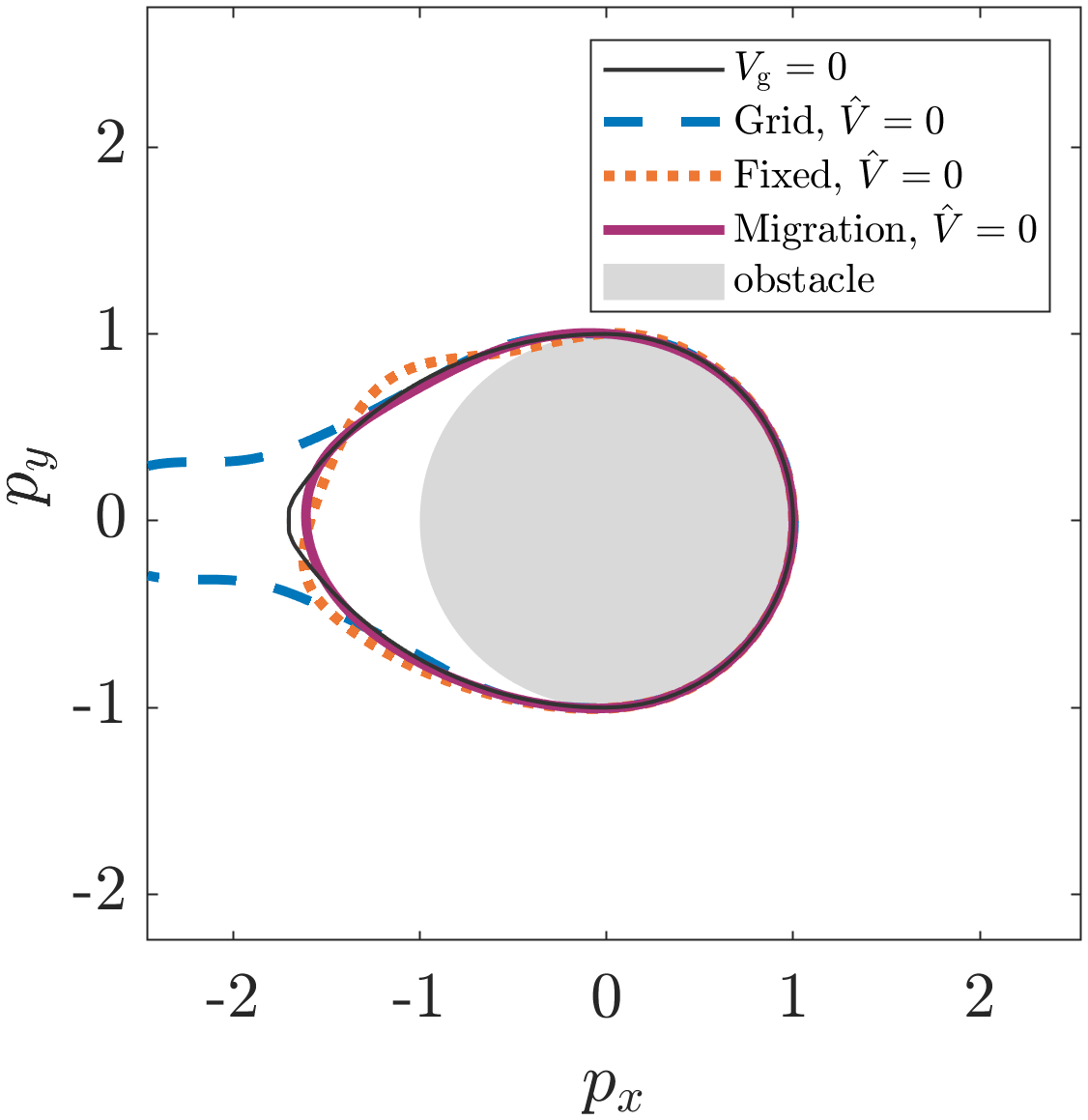}\label{fig:sa}}\hfill
  \subfloat[]{\includegraphics[width=0.48\linewidth]{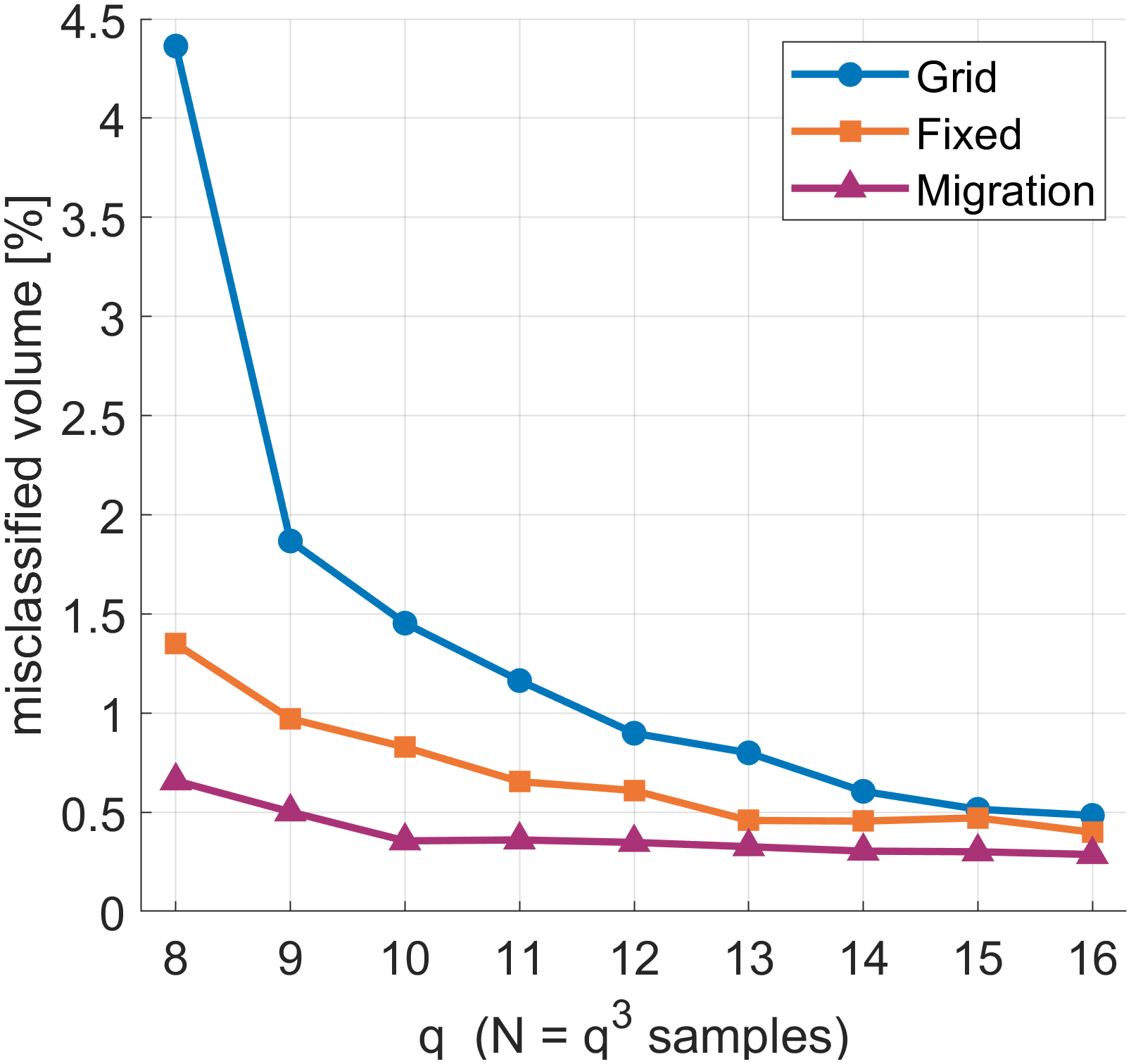}\label{fig:sb}}
  \caption{MCIS approximation by the three strategies.
  (a)~Zero-level curves of the dense-grid reference $V_{\mathrm{g}}$ and of the estimates $\hat{V}$ of the Grid, Fixed, and Migration strategies at $N = 10^3$ samples, on the slice $\theta = 0$.
  (b)~Misclassified volume against the budget $N = q^3$, relative to $V_{\mathrm{g}} = 0$.}
  \label{fig:strategies}
\end{figure}

The proposed method is evaluated on a Dubins vehicle whose state $x = (p_x, p_y, \theta)$ consists of the position and the heading.
The dynamics are $\dot{x} = (v\cos\theta,\; v\sin\theta,\; u)$, with the heading treated as periodic.
The GP uses the Mat\'ern~$5/2$ kernel on the embedding $[\,p_x,\,p_y,\,\sin\theta,\,\cos\theta\,]$ and the prior mean~\eqref{eq:prior}.
The remaining parameters are in Table~\ref{tab:params}.

\subsection{MCIS Approximation and Verification}
\label{sec:results_cis}

A single circular obstacle of radius $r$ is placed at the origin, so that the safety function is $l(x) = \sqrt{p_x^2+p_y^2} - r$.
Three placement strategies run the GP value iteration at the same budget $N = q^3$: Grid, a fixed uniform lattice with $q$ points per axis; Fixed, the samples kept at their initial positions; and Migration, the same samples updated by the proposed migration rule.
The solution of~\eqref{eq:vi} on a dense $81{\times}81{\times}61$ grid, denoted $V_{\mathrm{g}}$, is used only as the reference.
The accuracy of the boundary $\hat{V} = 0$ of the estimated MCIS $\hat{\Omega}$ is measured by the misclassified volume, the fraction of reference-grid states on the wrong side of $\hat{V} = 0$.

Figure~\ref{fig:strategies}(a) compares the three strategies with the reference at the budget $q = 10$, on the slice $\theta = 0$.
On this slice the vehicle heads in the positive $p_x$ direction, and the reference boundary encloses the obstacle and tapers into a wedge on the approach side, formed by the states from which no admissible turn avoids the obstacle.
The Grid strategy recovers the boundary around the obstacle but leaves the wedge open to the domain boundary.
The Fixed strategy closes the wedge but distorts it near the tip.
The proposed Migration strategy follows the reference most closely along the whole boundary, including the tip of the wedge.
At this budget, the misclassified volume of the Migration strategy is $0.37\,\%$, against $0.83\,\%$ for the Fixed strategy and $1.45\,\%$ for the Grid strategy.
The accuracy gain costs computation time.
At $q = 10$, one iteration takes $53\,\mathrm{ms}$ for the Grid and Fixed strategies and $97\,\mathrm{ms}$ for the Migration strategy, whose migration step adds the gradient computation and the sample update.
The three runs take $44\,\mathrm{s}$, $79\,\mathrm{s}$, and $146\,\mathrm{s}$, the Grid strategy settling after $840$ iterations and the other two running to the cap $k_{\max} = 1500$.

Figure~\ref{fig:strategies}(b) quantifies the comparison over budgets for $q = 8,\dots,16$.
At every budget, the Migration strategy attains the lowest error, followed by the Fixed strategy and then the Grid strategy.
The advantage of the Migration strategy is largest at small budgets, where placement matters most.
At $q = 8$, the misclassified volume of the Migration strategy is $0.67\,\%$, against $1.35\,\%$ for the Fixed strategy and $4.4\,\%$ for the Grid strategy.
 Even at $q = 8$, the Migration strategy thus attains the accuracy that the Grid strategy reaches only for $q \ge 14$, which reduces the sample count by a factor of about five.

The safe region of the CBF is verified next.
The CBF $h$ is synthesized from the final estimate $\hat{V}$ of the Migration strategy at $q = 10$, and Algorithm~\ref{alg:main} returns the margin $c = 0.1$, the first candidate that passes both the pre-check and the test.
Its safe region $\mathcal{C}$ covers $80\,\%$ of the domain.
The verification targets $\varepsilon_{\mathrm{v}} = 2.8 \times 10^{-4}$ and $\rho = 10^{-3}$ with $m = 150$ steps ($1.5\,\mathrm{s}$).
The margin grid gives $K = 51$ candidates, so Theorem~\ref{thm:cert} requires $N_{\mathrm{v}} \ge \ln(K/\rho)/\varepsilon_{\mathrm{v}} = 38\,713$ test states per test, and $N_{\mathrm{v}} = 40\,000$ are drawn uniformly on $\mathcal{C}$.
Ten of these states have no one-step segment among the tried inputs.
Their greedy segments return to $\mathcal{C}$ within $1.15\,\mathrm{s}$ and keep $\hat{V} \ge 0.020$, so they stay inside $\hat{\Omega}$.
All states pass, so $P(\mathcal{F}) \le 2.8 \times 10^{-4}$ holds with confidence at least $0.999$.

\begin{figure}[!t]
  \centering
  \includegraphics[width=0.74\linewidth]{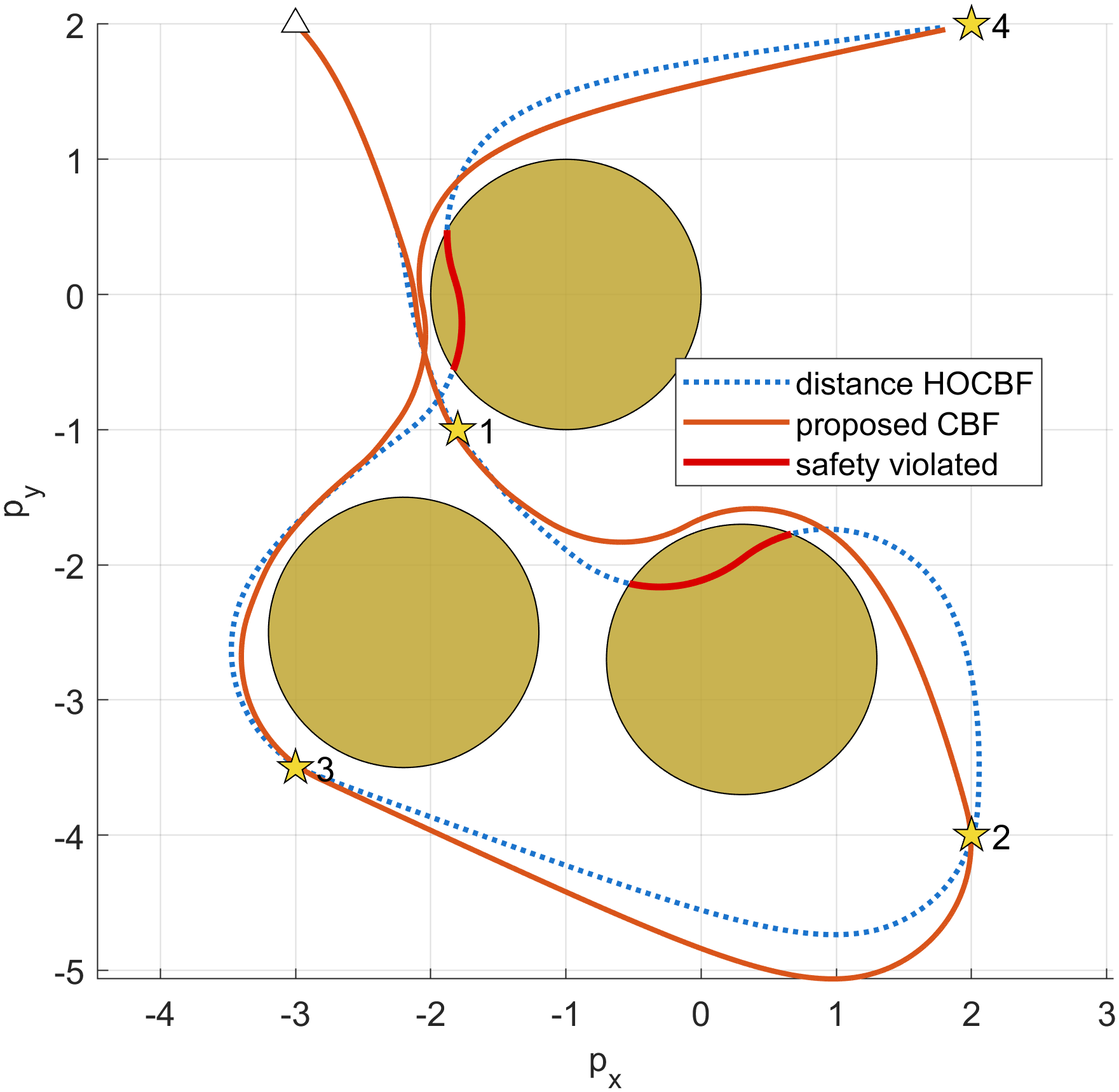}
  \vspace{-1.5ex}
  \caption{Closed-loop goal reaching among three obstacles. The numbered
  stars are the waypoints in visiting order, the triangle is the start, and
  the red segments mark the steps at which the safety
  constraint $l \ge 0$ is violated.}
  \label{fig:cl}
\end{figure}

\subsection{Safe Navigation among Multiple Obstacles}
\label{sec:results_traj}

Three circular obstacles with centers $o_j$ and radii $r_j$ define the safety function as the soft minimum~\eqref{eq:softmin} of $d_j(x) = \|(p_x,p_y) - o_j\| - r_j$ with $J = 3$ and $\lambda = 30$.
The vehicle visits four waypoints in sequence under a proportional heading controller, which serves as the nominal controller.
The proposed CBF is synthesized for this $l$ with the margin $c = 0.1$, which also passes the test of Theorem~\ref{thm:cert}, and applied in the safety filter~\eqref{eq:cbf_qp} with a linear class-$\mathcal{K}$ function.
When infeasible, the safety filter applies the input maximizing the left-hand side of its constraint.
The baseline is the distance high-order CBF (HOCBF)~\cite{xiao2021high}, which enforces $l - c$ of relative degree two through a second-order construction under the same nominal controller and input saturation.

Figure~\ref{fig:cl} shows the two filtered trajectories. Away from the obstacles, both constraints are inactive, and the trajectories coincide with the nominal motion. The difference appears where the vehicle
approaches an obstacle with its heading toward it.
The distance HOCBF uses only the current clearance and its rate, and its construction does not account for the input saturation.
Its constraint therefore becomes binding late, once the vehicle is close and headed inward, where the turn-rate bound leaves no input satisfying it.
The safety filter is then infeasible, and the vehicle enters the obstacles along the red segments, with the minimum of $l$ along its trajectory reaching $-0.35$. The proposed CBF inherits the turn limit from the
value function it approximates, so it activates while an avoiding
maneuver is still available and initiates the turn early. Along its trajectory, the minimum of $l$ is $0.07$, and the vehicle visits all four waypoints.

\section{Conclusions}
\label{sec:conclusions}

We presented a sample-based method that approximates the MCIS, synthesizes a CBF, and verifies its safe region a posteriori.
The samples migrate along the gradient of the GP estimate, with the safety function as prior mean, and come to rest as collocation points of the reachability recursion.
The CBF is synthesized from the settled estimate by subtracting a margin enlarged until its safe region passes the verification.
Randomized verification bounds the fraction of states in the safe region that violate the finite-step return condition.
The region extended by returning segments is a CIS when all states return.
On the Dubins vehicle, the migrating samples attained the accuracy of the Grid strategy with a fifth of the samples, and the synthesized CBF kept the vehicle safe where the distance HOCBF failed.
The guarantee remains probabilistic, and the GP refit cost limits the sample budget.
Future work includes higher-dimensional dynamics, deterministic estimation-error bounds that certify the margin, and sparse or online GP regression.

\bibliographystyle{IEEEtran}
\bibliography{cite_YH}

\end{document}